%% file: iclr2027_conference.tex
\documentclass{article} %
\usepackage{iclr2027_conference,times}

\input{math_commands.tex}

\usepackage{hyperref}
\usepackage{url}
\usepackage{booktabs}
\usepackage{amssymb}
\usepackage{graphicx}
\usepackage{enumitem}
\usepackage{amsfonts}
\usepackage{amsmath,amssymb}
\usepackage{dsfont} 
\usepackage{hyperref}
\usepackage{float}
\usepackage[T1]{fontenc}

\title{Multi-Resolution Generation of Electronic Health Records}

\author{Albert Hung \& Collin M.~Stultz \\
Massachusetts Institute of Technology \\
Cambridge, MA, USA
}

\iclrfinalcopy
\begin{document}

\maketitle
\lhead{Preprint}

\begin{abstract}

Generative models for electronic health records aim to synthesize plausible future clinical trajectories conditioned on a patient’s prior history. These approaches support a range of downstream applications, including risk stratification and phenotype discovery. However, most existing methods generate trajectories at a predetermined resolution -- on the order of hours or days -- making long-horizon forecasting computationally expensive and error-prone. The few approaches that incorporate multiple temporal resolutions scale poorly to multiple outcomes of interest and require costly training procedures. Thus, we present Multiple Resolution Generation of Electronic Health Records (MuRGEHR -- pronounced merger), a framework for the efficient generation at multiple resolutions over long horizons while remaining competitive in discrimination. MuRGEHR models the EHR time series as a hierarchical sequence of tokens representing different temporal resolutions. The model first constructs a coarse scaffold, which then serves as conditioning for synthesizing progressively finer resolutions. Across three datasets and multiple prediction horizons, this hierarchical strategy yields consistent gains in computational efficiency relative to autoregressive baselines while remaining competitive with regard to fidelity on downstream clinical tasks. 

\end{abstract}
\section{Introduction}
Clinical risk models that predict a patient's future state from their past history can improve care by enabling early intervention, better disease management, and more effective treatment options \citep{tomavsev2019clinically, muralitharan2021machine}. Such models are typically constructed for a given pre-specified endpoint, often leveraging a pretrained model that is fine-tuned for each downstream task \citep{behrt,medbert,cehrbert}. 

Generative models of electronic health records (EHR) offer an alternative way to sample a patient’s prospective clinical trajectory without having to specify predefined endpoints \citep{ethos, motor, kraljevic2024foresight}. During inference, the model auto‑regressively produces multiple future trajectories for a given patient via Monte Carlo rollout over a specified horizon. The likelihood of any observation within that horizon is then estimated from its empirical frequency across the sampled trajectories.  

Event‑stream generative models represent EHR as a temporally interleaved sequence of event tokens \citep{ethos, ares}, making the cost of generating a patient trajectory scale with the density of events within the horizon. By contrast, models that aggregate at the visit level or impose a fixed temporal granularity decouple cost from event density; their computational burden depends primarily on the length of the horizon, but the temporal resolution is predetermined and cannot adapt to the underlying data \citep{redekop2025zero}. This makes it difficult to capture the varying temporal dynamics of events. Moreover, a fine-resolution model is expensive to rollout for long-horizon tasks, and a coarse (low-resolution) model cannot predict tasks that occur at a smaller resolution. One approach is to pretrain a separate model per temporal resolution and fuse the outputs from these models for a given downstream task \citep{morgen}. However, pretraining separate generative models for each resolution is expensive and inference is still costly because one needs to rollout the trajectories at each resolution and then combine the results afterwards. 

To address these limitations, we developed a Multiple Resolution Generation of Electronic Health Records (MuRGEHR -- pronounced merger) method -  a single generative model over nested resolutions. The model conditions on a multi-resolution past context and generates multi-resolution future trajectories in a coarse-to-fine manner such that the finer resolutions are conditioned on the coarser ones. We utilize attention masking so that each coarse bin and its descendants are self-contained, which allows for generating the minimum number of tokens for any given horizon as well as parallel refinement once coarse trajectories are generated. We demonstrate performance benefits on downstream clinical tasks and quantify the computational benefits. 

Our contributions are:
\begin{itemize}[noitemsep]
\item We introduce a hierarchical framework for modeling health trajectories that captures both coarse (low‑resolution) and fine (high‑resolution) temporal structure.
\item We generate each future trajectory at multiple temporal resolutions, refining from low-to-high resolution, enabling a parsimonious representation in which clinically salient intervals can be synthesized at high resolution while less informative periods are modeled more coarsely.
\item MuRGEHR is a promising alternative to event stream models, achieving competitive performance on clinical tasks while using significantly less compute resources compared to event stream models by using a greedy approach that minimizes tokens and latency during generation for a given time horizon. 
\item We perform ablations to probe the effectiveness of our design choices, and we evaluate the uncertainty of our generations by leveraging our hierarchical generation process.
\end{itemize}

\section{Related Works}
Prior work in EHR modeling typically use sequence based models, such as transformers, and differ mainly in how time is discretized. Visit-level models aggregate events that occur in a single visit and model patient records as a sequence of encounters and some notion of time \citep{behrt,medbert,cehrbert}. However, these implementations do not model intra-visit time, which may span weeks, and are unable to predict when future events occur. Event-level models treat every event as a token, forming an event stream with interleaved time difference tokens \citep{ares, ethos, transformehr}. While these models can do autoregressive rollout to generate future trajectories, the sequence length of a patient trajectory reflects event density as opposed to a clinical window of interest. Moreover, in order to determine what happens at a specific time in the future, these models must generate all events that predate it, which is costly and allows for error to compound over long sequences. 

Grid models fix a time axis in advance and predict occupancy of codes per bin. This makes the budget a function of the horizon and allows for the modeling of multiple resolutions. MoRGen utilizes a mixture of experts over multiple temporal resolutions to capture the varying temporal dynamics between codes and demonstrates performant results in clinical tasks \citep{morgen}. However, it requires many pre-trained generative models over different temporal resolutions and rolling out several clinical trajectories for each model. Additionally, these models have yet to demonstrate the ability to achieve competitive performance compared with event stream models without supervision. 

A parallel line of work focuses on time‑to‑event models, which estimate each code’s hazard over a discrete time interval grid and integrate the resulting hazard function in closed form.  MOTOR utilizes a piecewise-exponential head on top of a pretrained encoder that outputs a per-time-interval hazard for each code \citep{motor}. This approach is computationally efficient because it avoids ordered rollouts, but its expressiveness is constrained by the piecewise‑constant hazard grid, which limits fine‑grained temporal predictions.

While hierarchical generation is well established outside of EHR generation, these methods are often used to achieve fine-grained outcomes more efficiently and are not evaluated on their coarse level readouts. Funnel-Transformer \citep{dai2020funnel} and Hourglass Transformers \citep{nawrot2022hierarchical} downsample tokens internally to save compute. MegaByte \citep{yu2023megabyte} first aggregates the sequence into patches and learns within and across patches. VAR \citep{tian2024visual} recasts image generation as residual predictions between resolutions. N-HiTS \citep{challu2023nhits} varies the sampling rate to create the hierarchy, and Pyraformer \citep{liu2021pyraformer} creates the hierarchy using convolutions. In all of these methods, performance is not evaluated at the level of the coarse hierarchy.  For Hourglass, MegaByte and Pyraformer the coarse temporal resolution corresponds to pooled hidden states with no observable attached; for VAR they are residual quantizations of a latent feature map, recoverable only by summing across all scales before decoding; for N-HiTS the levels are additive frequency components, so no individual stack output corresponds to a coarse forecast of the target. In sum, none of these models evaluate on their coarse readouts or utilize the coarse readouts during inference for performance benefits. This represents a missed opportunity as coarse readouts are cheap to obtain and contain useful information on longer time scales. 

\section{Methods}

\begin{figure}[H]
    \centering
    \includegraphics[width=1.0\textwidth]{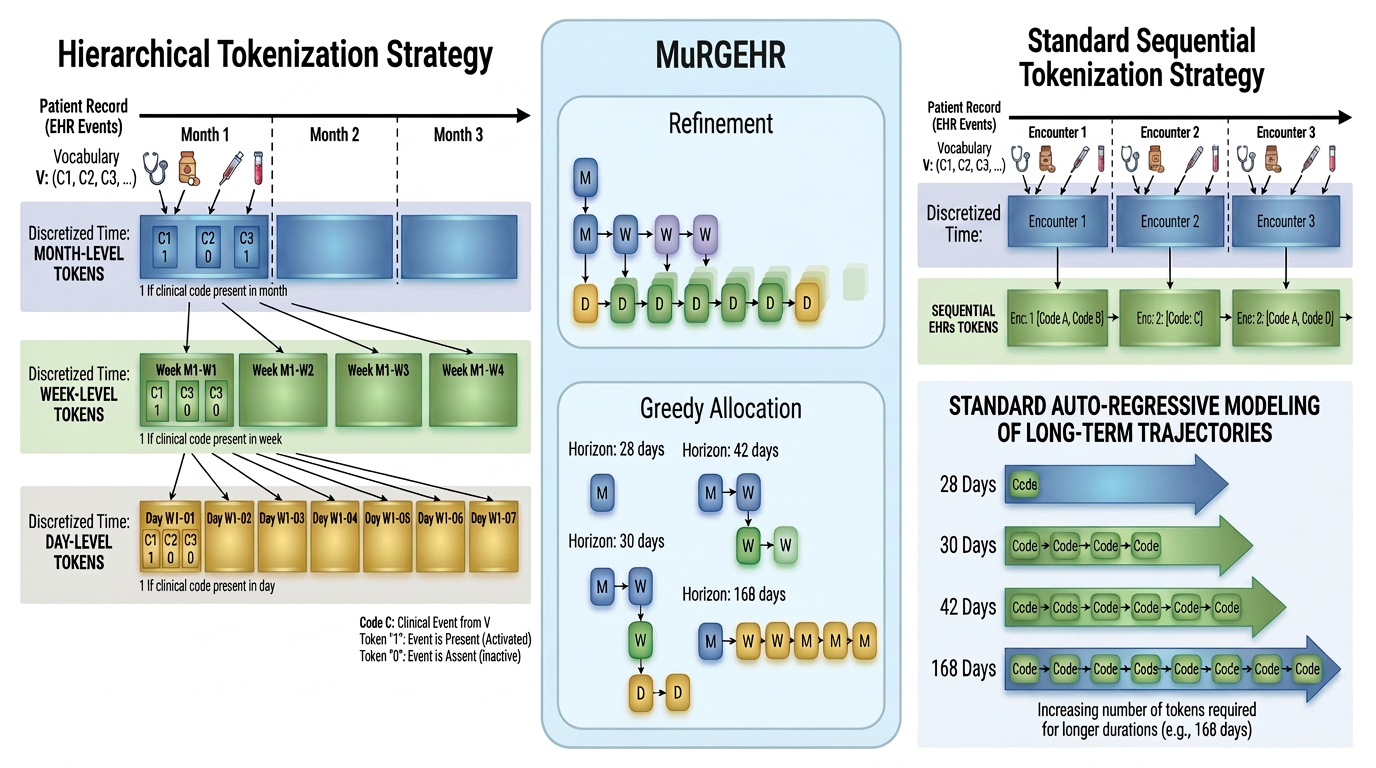}
    \caption{MuRGEHR's fixed sequence length per horizon with refinement and greedy decoding options compared to standard autoregressive models, where sequence length scales with event density.}
    \label{fig:arch}
\end{figure}

\subsection{Tokenization}
A patient record is a set of events over a fixed vocabulary of $V$ clinical codes, where each event is encoded as (code, timestamp). We discretize time into $n$ bins of different temporal lengths and represent the record as a binary tensor $x \in \{0,1\}^{V \times n}$, where $x_{c,b} = 1$ iff code $c$ occurs in bin $b$ as shown in Figure \ref{fig:arch}. This allows us to keep a fixed sequence length independent of event density of a patient. 

We represent each time bin by the pooled embedding of its active codes, following:

\begin{equation}
  h_b \;=\; \underbrace{\mathrm{Sum}\big(\{\,e_c : x_{c,b}=1\,\}\big)
            + \mathds{1}[\,b\text{ empty}\,]\, e_\varnothing}_{\text{pooled content}}
            \;+\; p_b \;+\; r_{\rho(b)},
\end{equation}

where $e_c$ is a learned code embedding, $e_\varnothing$ is a learned embedding for a bin with no active code (whose sum-pool would otherwise be exactly $\mathbf{0}$), $p_b$ is a temporal positional embedding, and $r_\rho$ a resolution embedding. All embeddings are in $\mathbb{R}^{256}$. Position embeddings are a learned absolute embedding for the ordinal index of $b$ within its own resolution. Resolution embeddings are a learned embedding that encapsulates the resolution of bin $b$ (month, week, or day). 

\subsection{Hierarchical Setup}
We begin by representing a patient timeline anchored at discharge using three temporal resolutions: month (28 days), week (7 days), and day corresponding to Coarse (C), Intermediate (I), and Fine (F). We use a 504 day window with 280 days of past context pre-discharge and 224 days of future post-discharge at all three resolutions flattened into a sequence.

Let $\rho$ represent a given resolution $\in \{C, I, F\}$ for coarse, intermediate, and fine and index it $\{0, 1, 2\}$. Let $n_\rho$ be the number of bins within each resolution over the 504 day context window length; i.e., $n_C = 18$, $n_I = 72$, $n_F = 504$ bins over the window. Each coarse bin together with its descendants (defined to be the bins at a finer resolution that span the same time) form a \emph{time chunk}. For example, a month level token has 4 associated week bins and a week covers 7 day bins.   

This nested hierarchy allows us to formulate predictions as a residual prediction task and allows the model to answer a given horizon query using a greedy allocation method that minimizes the number of tokens generated per trajectory.  Once a coarse (month) token is generated, the week head produces a correction that is added to the parent's (month's) upsampled logits, rather than producing an absolute logit itself.  A similar approach is applied to generating a day-level token, given a corresponding month and week-level token.

During training, coarse tokens attend to past history at all resolutions and any previous generated coarse token. Intermediate tokens attend to its parent coarse token and any previous intermediate token sharing the same coarse parent, and fine can attend to its parent coarse and intermediate token (one per resolution) and any previous fine token sharing the same coarse parent. 

\paragraph{Residual Predictions} Since the different resolutions of the grid are nested, a finer head does not need to predict the entire logit that may be present within its coarser parent. Thus, we formulate this as a residual prediction task where the coarsest resolution emits absolute logits and each finer one emits a correction. Thus, a fine logit is a coarse logit plus an intermediate correction plus a fine correction. The parent's logit is evenly distributed among its children and we then learn a residual correction to this value. This residual prediction mirrors the way we design the attention mask, perform readout, and do inference. 

\paragraph{Architecture.} MuRGEHR is a decoder-only transformer with $4$ layers, $4$
attention heads, hidden dimension $d = 256$ and feed-forward width $4d$.  The output head (one per resolution) is a two-layer MLP to $V$ independent sigmoids per bin, with one head per resolution. We optimize using cross-entropy per resolution weighted by the number of bins.

\paragraph{Loss Function}
Let $\ell^{\rho}_{c,b}$ be the logit the model emits for code $c$ in bin $b$. Only observed cells of the generated region are scored: $\mathcal{O}_\rho = \{(c,b) : b \ge \beta_\rho,\ o^{\rho}_{b} = 1\}$, where $o^{\rho}_{b}$ indicates that bin $b$ lies within the patient's follow-up. Then
\begin{equation}
  \mathcal{L}(\theta)
  \;=\; \sum_{\rho} w_\rho \,
        \frac{1}{|\mathcal{O}_\rho|}
        \sum_{(c,b)\in\mathcal{O}_\rho}
        \mathrm{BCE}\!\left(\sigma\big(\ell^{\rho}_{c,b}\big),\ x^{\rho}_{c,b}\right),
  \qquad
  w_\rho = \frac{R\,n_\rho}{\sum_{\rho'} n_{\rho'}} .
\end{equation}
The per-resolution weights, $ w_\rho$, are proportional to bin count rather than uniform because uniform weighting would skew the model towards the coarser resolutions due to the fewer tokens. Because the month grid has $28\times$ fewer bins than the day grid, each month bin would receive $28\times$ the gradient of each day bin if using uniform weighting. Setting $w_\rho \propto n_\rho$ cancels that factor and gives every bin equal weight, normalized to sum to the number of resolutions $R$: $w = (0.09, 0.36, 2.55)$ for $(18, 72, 504)$ bins.

\subsection{Inference}
Given a horizon of interest, we use a greedy algorithm to minimize the number of tokens generated until the horizon is reached (Fig. \ref{fig:arch}). This means greedily allocating months, then weeks, and finally days until the horizon of interest is reached and not refining the resolutions for coarse allocations. To mirror the training setup, the coarse parent of any finer resolution will also be generated to act as conditioning but will not be evaluated. Thus, for 28 days, 30 days, 6 week, and 6 month evals, MuRGEHR will evaluate using 1 month token, 1 month and 2 day tokens, 1 month token and 2 week tokens, and 6 month tokens respectively, but for 30 day and 6 week, generate an additional month and week token and month token respectively. 

\section{Experimental Setup}
\subsection{Datasets}
We evaluate our approach on two publicly available datasets—MIMIC‑IV \citep{mimic} and EHR‑Shot \citep{ehrshot}—as well as a private health‑system dataset (Hospital A) comprising heart‑failure patients receiving care at large tertiary centers. Dataset statistics are located in Appendix A.1 (Table \ref{tab:datasets}, \ref{tab:prevalence}). Performance is assessed across a set of clinically relevant endpoints (elevated creatinine; decreased levels of hematocrit, hemoglobin, leukocyte (WBC), platelet; presence of death, readmission, and ICU and ED admission when applicable) commonly used for risk stratification and management in heart disease.

\subsection{Baselines}
We compare MuRGEHR to three autoregressive baseline approaches:
\begin{enumerate}[nosep]
    \item We train single resolution models using only month tokens, week tokens, and day tokens. Each model only sees one resolution of past patient history and is asked to generate trajectories at the same temporal resolution. The architecture is the same as MuRGEHR, with the exception of the multi-resolution heads. We refer to these as month, week, and day models corresponding to their resolution.
    \item We also train an event stream model where each token can be a code or time interval; i.e., observed time intervals are part of the model's vocabulary with the smallest time delta being a minute. The architecture is the same as MuRGEHR, with the exception of the multi-resolution heads. We refer to this model as the event stream model.
    \item ETHOS is retrained on each dataset with a matched sequence length \citep{ethos}.
\end{enumerate}

Additional implementation details are located in Appendix~\ref{app:training}.

\subsection{Evaluation}
We generate 100 trajectories for each query. We report the AUROC. The AUPRC and Expected Calibration Error (ECE) are in Appendix~\ref{app:auprc} (Tables~\ref{tab:auprc_mimic_combined_all}, \ref{tab:auprc_ehrshot_combined_all}, \ref{tab:hospitala_auprc_all_horizons}) and Appendix~\ref{app:ece} (Tables~\ref{tab:ece_mimic_combined_all}, \ref{tab:ece_ehrshot_combined_all}, \ref{tab:hospitala_ece_all_horizons}). We also report the leave-one-out trajectory standard jackknife error.
 
\section{Results}
\input{tables/mimic_combined}
\input{tables/ehrshot_combined}
\input{tables/hospitala_combined}

We define the single outcome task to be whether or not an abnormal lab or a given event occurred within a time horizon: $\mathrm{fires}(A,H) \;=\; [\,\tau_A < H\,]$, at $H \in \{30, 168\}$ days. 

At a fixed sample budget, MuRGEHR demonstrates strong performance compared to the best performing baseline (Tables \ref{tab:mimic_combined}, \ref{tab:ehrshot_combined}, \ref{tab:hospitala_combined}). While ETHOS has a higher macro-AUC and macro-AUPRC, MuRGEHR remains competitive at a small fraction of the generation cost; the average per discharge latency and tokens of MuRGEHR for a single trajectory with no speedups (KV caching \citep{kvcache} or vLLm \citep{vllm}) is significantly lower than all models except the coarsest resolution one (Tables \ref{tab:mimic_combined}, \ref{tab:ehrshot_combined}, \ref{tab:hospitala_combined}). To generate the rest of the figures, we use speedups where applicable for practical reasons, including vLLm and fp16 for ETHOS, KV caching for single-resolution and event stream baselines, and fp16 for MuRGEHR. 

At the same compute budget (i.e., given the same compute time and generating to the longest horizon and evaluating all horizons from the same rollout), MuRGEHR matches or exceeds ETHOS for AUC and AUPRC (see Appendix~\ref{app:auprc} Table \ref{tab:auprc_mimic_combined_all}, \ref{tab:auprc_ehrshot_combined_all}, \ref{tab:hospitala_auprc_all_horizons}) with the exception of AUPRC on EHRSHOT, which is the smallest dataset. We compare them at equal wall-clock time, where MuRGEHR is allowed to generate as many trajectories as it can given exactly the amount of time it took ETHOS to generate its 100 trajectories for the held out cohort. Even though ETHOS ran with vLLm (both used fp16), MuRGEHR (no caching) is able to generate 6x-10x more trajectories given the same amount of time. Moreover, when we compare performance, MuRGEHR begins to outperform ETHOS on AUROC and AUPRC. Additional horizons are in Appendix A.2 (Table \ref{tab:mimic_combined_28_42}, \ref{tab:ehrshot_combined_sup}, \ref{tab:hospitala_auroc_28_42d}, \ref{tab:auroc_mimic_short_horizon}, \ref{tab:auroc_ehrshot_short_horizon}, \ref{tab:hospitala_auroc_short}) and the same conclusions hold. 

\subsection{Calibration Analysis}\label{sec:calibration}
\begin{figure}[t]
    \centering
    \includegraphics[width=1.0\textwidth]{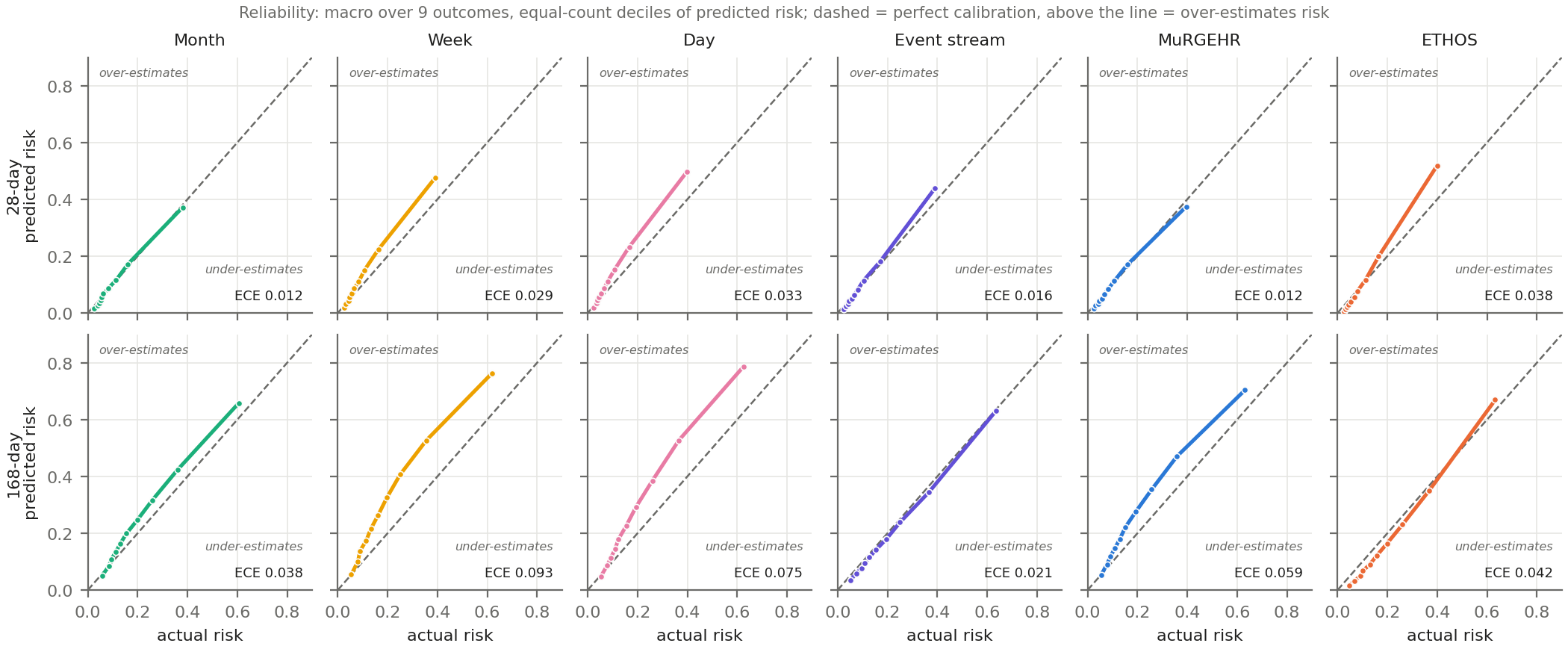}
    \caption{Reliability diagrams at 28 and 168 days on MIMIC (equal-count deciles).}
    \label{fig:relia_grid_mimic}
\end{figure}
\begin{figure}[t]
    \centering
    \includegraphics[width=1.0\textwidth]{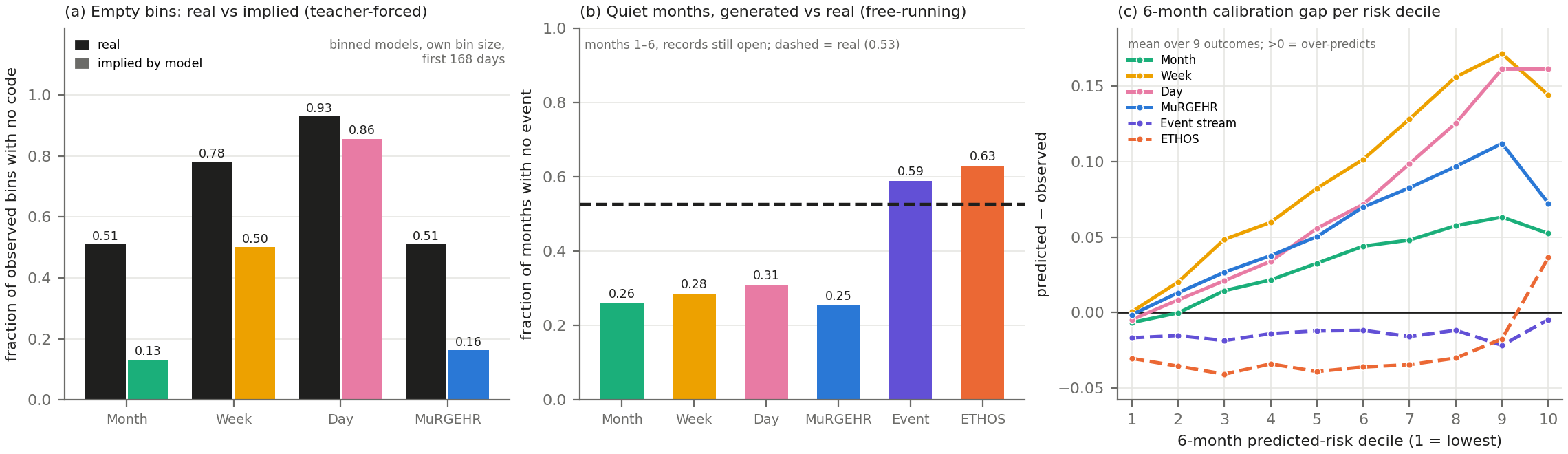}
    \caption{Calibration plots on MIMIC. a) single bin calibration compared to ground truth prevalence of empty bin. b) aggregated prevalence of months with no event compared to generated prevalence. c) per bin signed calibration error over 6 month horizon.}
    \label{fig:calib_mimic}
\end{figure}

MuRGEHR's multi-resolution approach coupled with independent sigmoid decoding results in over-estimating the occurrence of some codes over long time horizons. For example, under independent sigmoid decoding, $P(\text{empty}) = \prod_{c=1}^{V} (1 - p_c)$, which shrinks quickly when many codes have moderate probability. We plot reliability diagrams at 28 days and 168 days for MIMIC (Fig \ref{fig:relia_grid_mimic}). These data demonstrate that risk-overestimation is greater at the 6-month horizon relative to the 28-day horizon. 

To explicitly demonstrate that multi-resolution and the other binned models tend to overestimate code-occurrence, we compare the model’s predicted probability that the next bin is empty with the observed fraction of empty bins. Given the true patient history via teacher forcing, the probability that the next bin is empty is far lower than the real rate of empty bins (Fig. \ref{fig:calib_mimic}). Similar trends hold for the other datasets shown in Fig.  \ref{fig:reliab_ehrshot},\ref{fig:calib_ehrshot},\ref{fig:reliab_hosp_a}, \ref{fig:calib_hosp_a}.

With respect to the etiology of MuRGEHR’s over-predictions over long time horizons, we note that MuRGEHR was trained where each bin (independent of resolution) contributes the same amount to the loss function; e.g., the month resolution head receives only 3\% of the training signal. While this does not yield worse discrimination, we hypothesize that this is what leads to the overpredictions that compound over the six-month rollout. Possible solutions may be reweighting the month head or including an empty bin as part of the vocabulary. We leave this for future work. 

\subsection{Convergence Analysis}
\begin{figure}[t]
    \centering
    \includegraphics[width=1.0\textwidth]{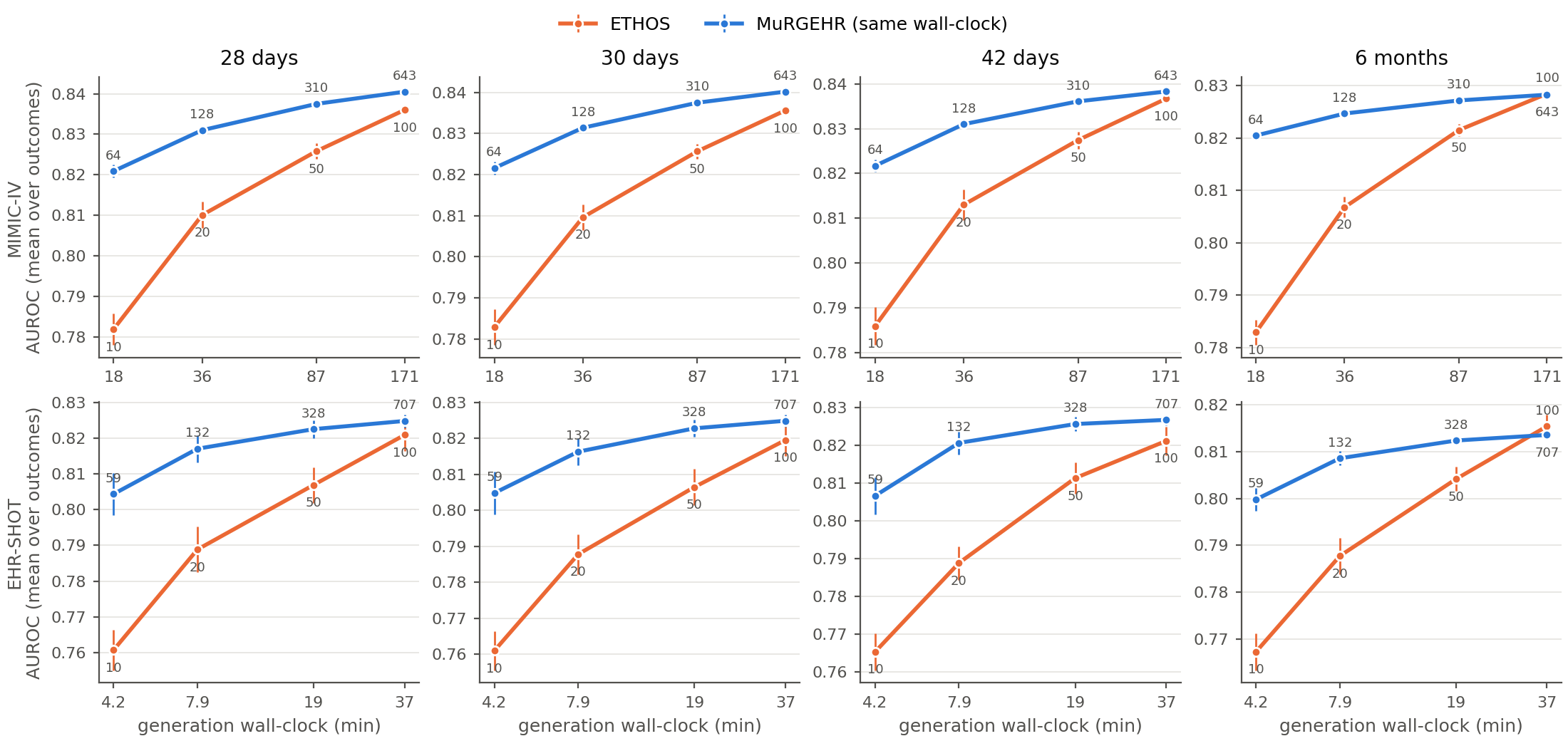}
    \caption{Macro AUROC as a function of wall clock.}
    \label{fig:wallclock_conv}
\end{figure}
We plot macro AUROC as a function of wall time (Fig. \ref{fig:wallclock_conv}). We notice that on MIMIC and EHRShot, MuRGEHR achieves higher macro AUROC at shorter wall times and the difference gets closer with longer wall times. These findings hold for Hospital A as well (Fig. \ref{fig:walltime_auroc_hospa}).
\subsection{Ablations}
\input{tables/ablation}
We perform three ablations on a 50k subset of MIMIC's training data and evaluate on a 5k matched prevalence subset of the held out portion. We first remove the residual prediction head and instead force each resolution to output its own absolute logits. We also choose to evaluate whether we need multi-resolution past patient history, or whether we can just use the coarse resolution, which would save memory and compute. Lastly, we ablate the per-chunk attention mask compared with full attention over every token. Results are shown in Table \ref{tab:ablations}. Additional horizons are shown in Appendix A.5 (Table \ref{tab:ablation_sup}).

The residual predictions from finer resolutions improves the predictions with the exception of death. This suggests that the residual aids in performance of commonly occurring events and may not help with these rare event outcomes. 

The second ablation restricts the coarse resolution to attend only to the coarse past, rather than the past at every resolution. While there is a slight drop off in performance at longer horizons, the compute budget is decreased significantly from 331 tokens of past conditioning to just 11 tokens. We also achieve latency performance benefits. This suggests that it may not be necessary to condition on all resolutions. 

Lastly, we evaluate the use of the sparse, per-chunk attention mask with a full causal attention mask. This greatly increases latency during inference. The results suggest that the performance gains are marginal, with much larger compute costs.

\subsection{Uncertainty Analysis}
We stratify discharges by identifying cases where the model exhibits uncertainty. To do this, we exploit the multi‑resolution structure of our predictions. Each coarse‑resolution token can be expanded into its constituent fine‑resolution tokens, and we expect these resolutions to be mutually consistent. For example, if a code is active on day 3, it should also appear in week 1 and month 1. Because this consistency is not explicitly enforced during training, any disagreement between resolutions serves as a proxy for model uncertainty.

For each trajectory and resolution pair, we compute the fraction of (code, parent‑cell) pairs in which the parent and its OR‑pooled children disagree, normalized by the number of pairs where either is active. We measure this disagreement between week and month resolutions—avoiding day‑level generation for computational efficiency and also compute an aggregate disagreement score across all resolutions. Using these uncertainty estimates, we report AUROC separately for the most confident (keep the k (90 or 75) percent the model is most confident in) and least confident discharges in Table \ref{tab:unc_auroc_unstrat}, evaluated on the greedy‑allocated query set. 

\input{tables/uncertainty}
Using this ranking, MuRGEHR achieves improved performance on its confident predictions compared to its least confident predictions with the exception of 75\% threshold at 28 days using align month and week. This is likely due to the small sampling from month and week pairs (4 per trajectory) as we see the performance shift drastically when evaluating 6 months at the same threshold. 

\section{Conclusion}
We introduce MuRGEHR, a generative model over nested multi-resolution EHR data. By tokenizing each time bin, we fix the sequence length for every given patient, allowing the three resolutions to share a sequence as opposed to event stream models where event density may cause significantly longer sequences over the same time period. The unified framework allows information to propagate across time points, and the masking scheme allows for efficient answering of queries by emitting the coarsest token that answers it. Across all datasets, MuRGEHR performs competitively against single resolution grid models, an event stream baseline, and ETHOS on single-outcome tasks over various time horizons. We show the compute efficacy of MuRGEHR compared to the other autoregressive methods in terms of generated tokens and time, and given equal wall-time, demonstrate stronger performance, particularly at longer horizons. Lastly, we perform ablations to motivate the various design choices and show that we can identify uncertain predictions for further analysis or increased trajectory generation. 
\newpage
\subsection*{AI use statement}
In this work, we used generative AI tools to: design or provide feedback on research methodology or experiments, and implement methods. We have not used generative AI tools for: generating synthetic datasets, helping in the development of theoretical models or conceptual framework, formulating mathematical claims, providing critical ingredients for proving mathematical claims, assisting in the writing of proofs, proposing or refining hypotheses, assisting with translation, cleaning and reformatting dataset, supporting qualitative and thematic data analysis, and interpreting results. Additionally, we used generative AI tools for: drafting and editing the manuscript, and generating figures. We have reviewed all AI assisted work. LLM generated code was reviewed for correctness. Generated figures were reviewed for correctness. We reviewed all AI assisted writing and have edited it in accordance with our work. We take responsibility for the final content of this work, including text, claims or artifacts produced with the aid of generative AI.

\bibliography{iclr2027_conference}
\bibliographystyle{iclr2027_conference}

\newpage
\appendix
\section{Additional Results}\label{app:results}
\setcounter{figure}{0}
\setcounter{table}{0}

\renewcommand{\thetable}{A.\arabic{table}}
\renewcommand{\thefigure}{A.\arabic{figure}}
\renewcommand{\theHtable}{A.\arabic{table}}
\renewcommand{\theHfigure}{A.\arabic{figure}}
\subsection{Dataset Statistics}
\input{tables/dataset}
\subsection{Additional Horizons}
\subsubsection{Benchmarking}
\input{tables/mimic_combined_sup}
\input{tables/ehrshot_combined_sup}
\input{tables/hospitala_combined_sup}
\subsubsection{Benchmarking on shorter horizons}
\input{tables/auroc_mimic_short_horizon}
\input{tables/auroc_ehrshot_short_horizon}
\input{tables/auroc_hosp_a_short_horizon}
At shorter horizons (1, 3, and 10 days), our results indicate that MuRGEHR remains competitive with fine-resolution models, rather than consistently outperforming them (Tables \ref{tab:auroc_mimic_short_horizon}, \ref{tab:auroc_ehrshot_short_horizon}, \ref{tab:hospitala_auroc_short}). On MIMIC, MuRGEHR does not outperform the day model or ETHOS at 100 trajectories. Under matched wall-clock time, it generates only slightly more trajectories than ETHOS, consistent with the limited efficiency advantage over a 10 day rollout. On Hospital A, all three models perform similarly at 100 trajectories across the evaluated horizons. With 197 trajectories under matched wall-clock time, MuRGEHR outperforms the other models at all three horizons; the larger trajectory count reflects the use of an A100 rather than a V100. On EHRSHOT, the day model performs worse than ETHOS at every horizon and worse than MuRGEHR at 3 and 10 days. At 100 trajectories, MuRGEHR’s performance approaches that of ETHOS as the horizon increases. Taken together, these results show that a single multi-resolution model can remain competitive at short horizons, while its main advantage lies in longer-horizon estimation. 

\subsection{Additional Benchmarking}
\input{tables/additional_benchmarking_30d}
\input{tables/additional_benchmarking_6months}
\input{tables/additional_benchmarking_ece_auprc}
We compare MuRGEHR with MoRGen and MOTOR in tables \ref{tab:auroc_30d_baselines} and \ref{tab:auroc_168d_baselines}. Both methods were originally presented and evaluated in supervised settings, rather than zero-shot approaches. We clarify the evaluation setting and limitations of each comparison below. 

MoRGen uses rollouts from generative models operating at different temporal resolutions to train a classifier for pre-specified tasks, combining the trajectories through a supervised mixture of experts. On MIMIC-IV, MoRGen achieves a slightly higher macro AUROC than MuRGEHR (at matched wall-time to ETHOS) at 30 days, and the two are tied at 6 months.  On EHRSHOT, MuRGEHR with 100 trajectories slightly underperforms MoRGen at 30d and exceeds MoRGen with matched wall-clock time; on the 6 month horizon, MuRGEHR outperforms MoRGen at both 100 trajectories and matched wall-clock time. On Hospital A, MuRGEHR outperforms MoRGen at 100 trajectories and matched wall-clock time at all horizons. We notice that MoRGen is better calibrated especially at long horizons (Table \ref{tab:motor_auprc_ece}), likely due to its supervised mixture-of-experts on each task. 

MOTOR is originally trained on codes disjoint from the evaluation codes, followed by a  linear probe or fine-tuning trained on the evaluation codes. For our zero-shot comparison, we instead include the evaluation codes in MOTOR’s training set. This adaptation was neither proposed nor evaluated in the original paper, and we make this distinction explicit when reporting the results. 

At 100 trajectories, MuRGEHR outperforms MOTOR on EHRSHOT at both the 30-day and six-month horizons, and on Hospital A at the 30-day horizon. Additional trajectories are needed to outperform MOTOR on MIMIC at both horizons and to match its performance on Hospital A at six months. 

We acknowledge that a single-pass model such as MOTOR has lower inference cost. However, MOTOR addresses a narrower prediction target: the time to the first occurrence of a given code. In our evaluations, it is also less well calibrated on the large datasets across all evaluated horizons (Table \ref{tab:motor_auprc_ece}). In contrast, autoregressive models produce trajectories that can subsequently be queried for properties such as event recurrences, counts, and ordering. 

\subsection{Expanded Vocabulary Size}
\input{tables/expanded_vocab_mimic}
\input{tables/expanded_vocab_ehrshot}
\input{tables/expanded_vocab_hospital_a}

We evaluate whether or not our results scale to substantially larger vocabularies. We retain the original codes and add all codes observed in at least 1,000 training patients for MIMIC and Hospital A, and at least 100 training patients for EHRSHOT. This yields vocabularies of 12,370, 24,441, and 5,736 codes for MIMIC, Hospital A, and EHRSHOT, respectively. 

MuRGEHR maintains strong predictive performance with these larger vocabularies (Tables \ref{tab:auroc_mimic_v1000_combined_all}, \ref{tab:auroc_per_outcome_largevocab_ehrshot},\ref{tab:auroc_largevocab_hospa}). On MIMIC, at 100 trajectories, it performs best at every horizon except 28 days, where it is slightly behind the event-stream model; with additional trajectories (corresponding to equal wall-clock time), it performs best at all evaluated horizons. On EHRSHOT, it outperforms all baselines at 100 trajectories, and the advantage increases with additional trajectories. On Hospital A, it performs best among the evaluated baselines, including ETHOS, at 100 trajectories at every horizon except six months, where the month model performs slightly better. The larger vocabularies do, however, substantially reduce MuRGEHR’s latency advantage: in the time ETHOS takes to generate 100 trajectories, MuRGEHR generates 156 on MIMIC, 222 on EHRSHOT, and 228 on Hospital A. This reduction reflects the dense implementation of each bin’s bag representation. A sparse implementation offers scope for further optimization; we measured approximate speedups of 1.5x on EHRSHOT, 2.5x on MIMIC, and 4x on Hospital A. These results support MuRGEHR’s predictive performance with larger vocabularies while highlighting the importance of implementation efficiency at this scale. 

\subsection{Ablation Results}
\input{tables/ablation_sup}
\subsection{AUPRC}\label{app:auprc}
\input{tables/auprc_mimic_sup}
\input{tables/auprc_ehrshot_sup}
\input{tables/hospitala_auprc}

\subsubsection{AUPRC on shorter horizons}
\input{tables/auprc_mimic_short_horizon}
\input{tables/auprc_ehrshot_short_horizon}
\input{tables/auprc_hosp_a_short_horizon}

\subsubsection{Expanded Vocabulary Size AUPRC}
\input{tables/expanded_vocab_mimic_auprc}
\input{tables/expanded_vocab_ehrshot_auprc}
\input{tables/expanded_vocab_hosp_a_auprc}

\subsection{ECE}\label{app:ece}
\input{tables/ece_mimic_sup}
\input{tables/ece_ehrshot_sup}
\input{tables/hospitala_ece}
\subsubsection{ECE on shorter horizons}
\input{tables/ece_mimic_short_horizon}
\input{tables/ece_ehrshot_short_horizon}
\input{tables/ece_hosp_a_short_horizon}

\subsubsection{Expanded Vocabulary Size ECE}
\input{tables/expanded_vocab_mimic_ece}
\input{tables/expanded_vocab_ehrshot_ece}
\input{tables/expanded_vocab_hosp_a_ece}

\subsection{Benchmarking on Windows with Varying Resolution}
Additionally, to evaluate the generation of clinically salient intervals at high resolution, we evaluate the occurrence of codes in a week (day 28-34) at two resolutions for MuRGEHR (week and days). The corresponding clinical scenario may be that this patient is scheduled for a procedure 35 days after discharge. The clinician may be interested in the patient state leading up to that day. Thus, we evaluate MuRGEHR’s predictions over this window at both a week resolution (1 week token) and at the individual day level (7 day tokens) in tables \ref{tab:mimic_auroc_win28},\ref{tab:ehrshot_auroc_win28}, and \ref{tab:hospitala_auroc_win28}.

We show that we can generate this period at both resolutions with little performance degradation and outperforming all other models. Thus, we claim that by adjusting the resolution with which we would like our generation to be at, we are able to generate clinically important intervals at high resolution, with the main tradeoff being latency. 
\input{tables/window_mimic_auroc}
\input{tables/window_ehrshot_auroc}
\input{tables/window_hosp_a_auroc}
\subsubsection{AUPRC on Windows with Varying Resolution}
\input{tables/window_mimic_auprc}
\input{tables/window_ehrshot_auprc}
\input{tables/window_hosp_a_auprc}
\subsubsection{ECE on Windows with Varying Resolution}
\input{tables/window_mimic_ece}
\input{tables/window_ehrshot_ece}
\input{tables/window_hosp_a_ece}

\subsection{Additional Figures}\label{app:figures}
\begin{figure}[H]
    \centering
    \includegraphics[width=1.0\textwidth]{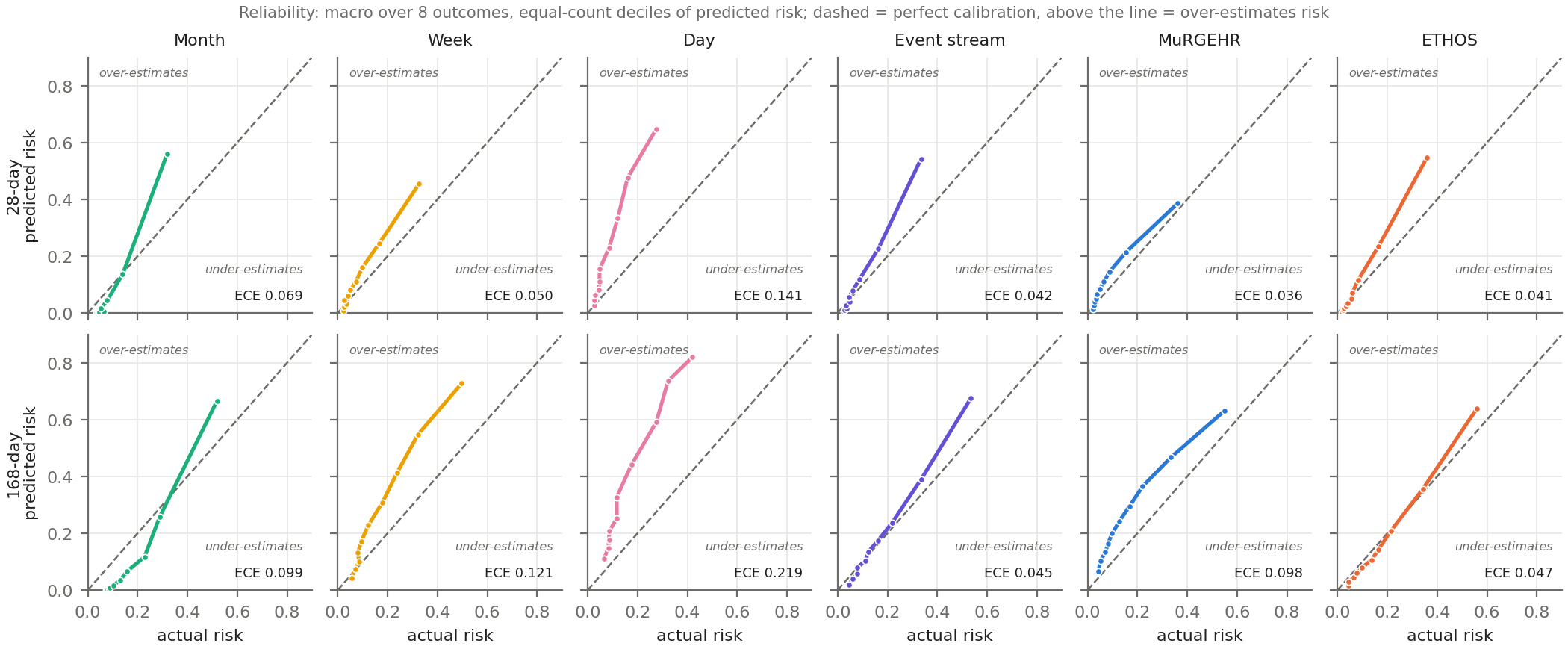}
    \caption{Reliability diagrams at 28 and 168 days on EHRSHOT (equal-count deciles).}
    \label{fig:reliab_ehrshot}
\end{figure}

\begin{figure}[H]
    \centering
    \includegraphics[width=1.0\textwidth]{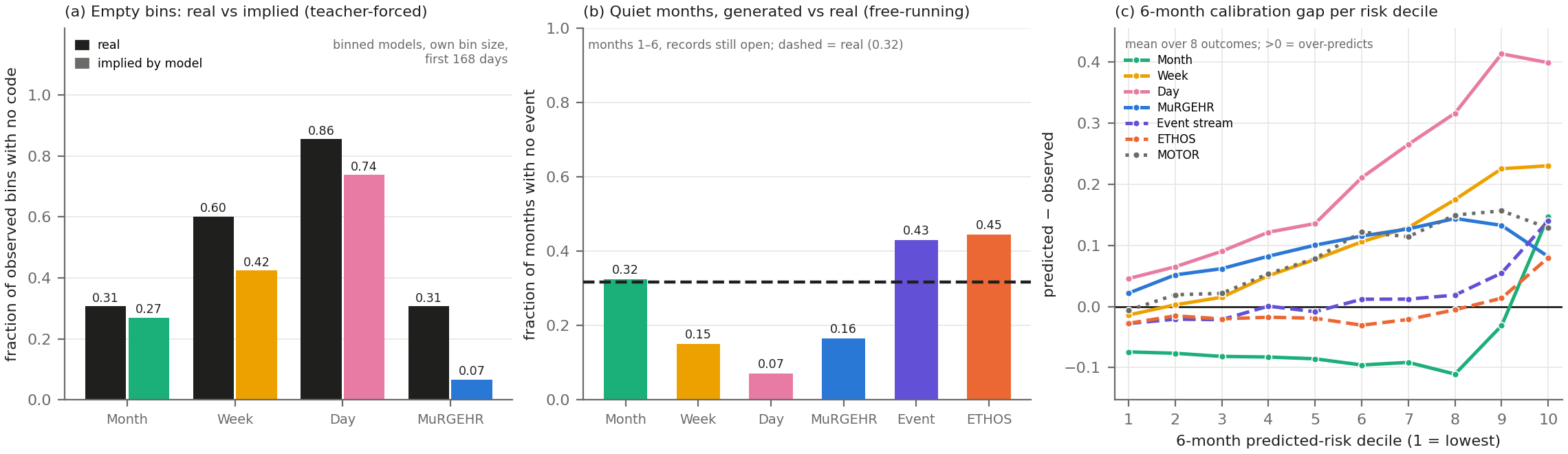}
    \caption{Calibration analysis on EHRSHOT. (a) Model-implied vs.\ real fraction of empty bins under
    teacher forcing. (b) Generated vs.\ real fraction of months with no event over a 6-month rollout.
    (c) Signed calibration gap (predicted $-$ observed) per risk decile at 6 months.}
    \label{fig:calib_ehrshot}
\end{figure}

\begin{figure}[H]
    \centering
    \includegraphics[width=1.0\textwidth]{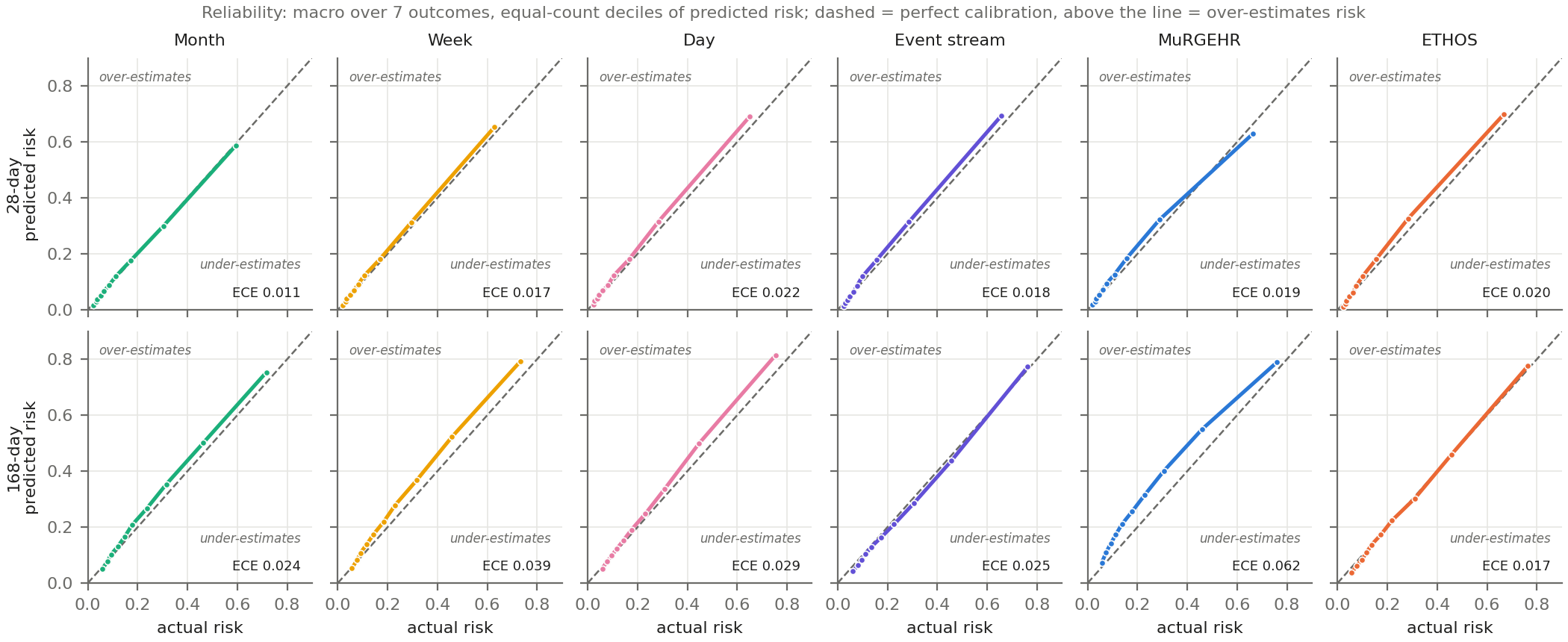}
    \caption{Reliability diagrams at 28 and 168 days on Hospital A (equal-count deciles).}
    \label{fig:reliab_hosp_a}
\end{figure}

\begin{figure}[H]
    \centering
    \includegraphics[width=1.0\textwidth]{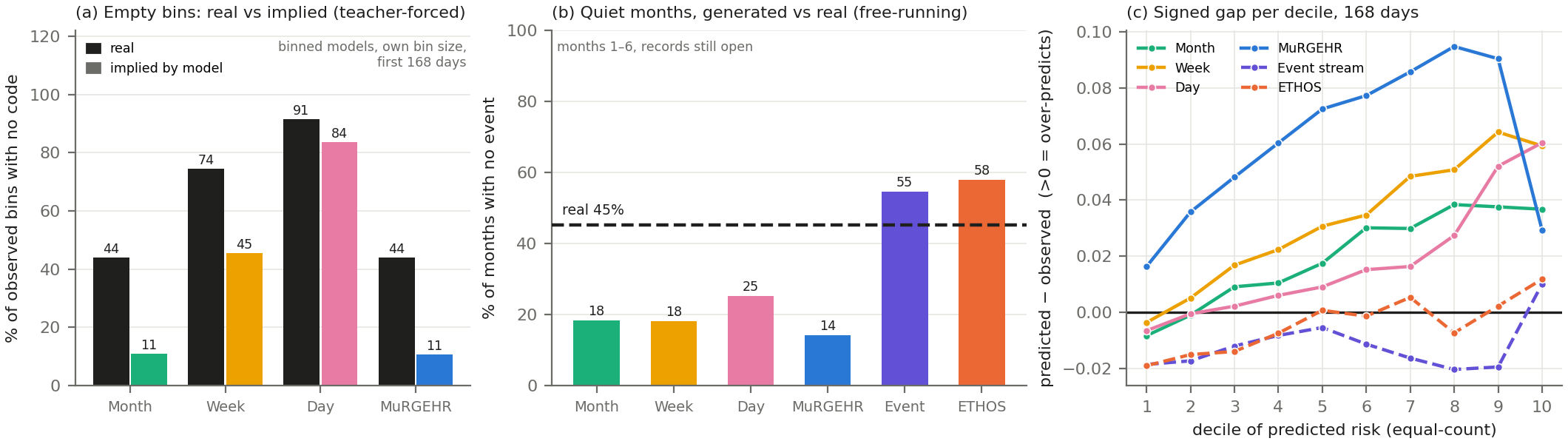}
    \caption{Calibration analysis on Hospital A. (a) Model-implied vs.\ real fraction of empty bins under
    teacher forcing. (b) Generated vs.\ real fraction of months with no event over a 6-month rollout.
    (c) Signed calibration gap (predicted $-$ observed) per risk decile at 6 months.}
    \label{fig:calib_hosp_a}
\end{figure}

\begin{figure}[H]
    \centering
    \includegraphics[width=1.0\textwidth]{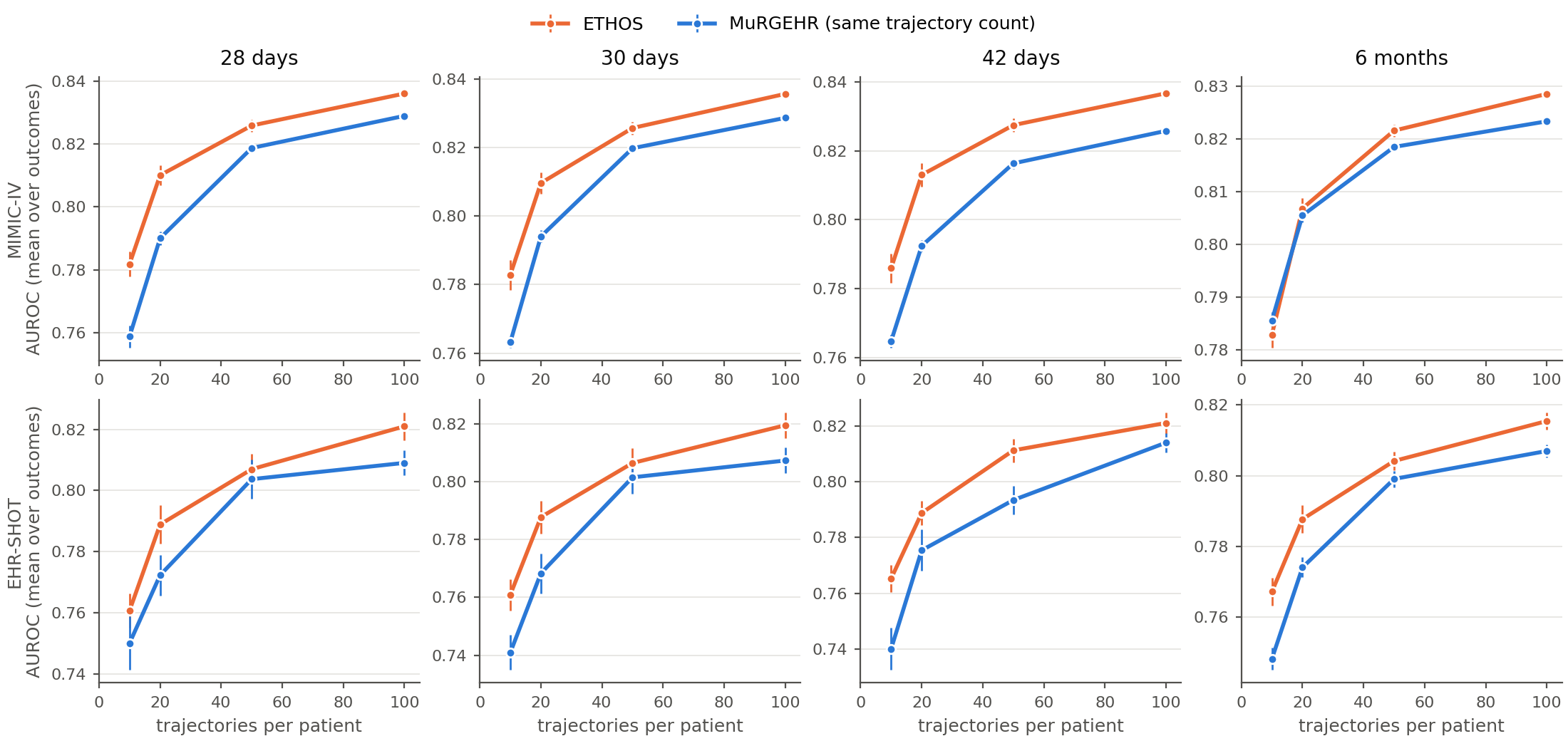}
    \caption{Macro AUROC as a function of the number of generated trajectories on MIMIC-IV and EHRSHOT.}
    \label{fig:traj_auroc_ehrshot_mimic}
\end{figure}

\begin{figure}[H]
    \centering
    \includegraphics[width=1.0\textwidth]{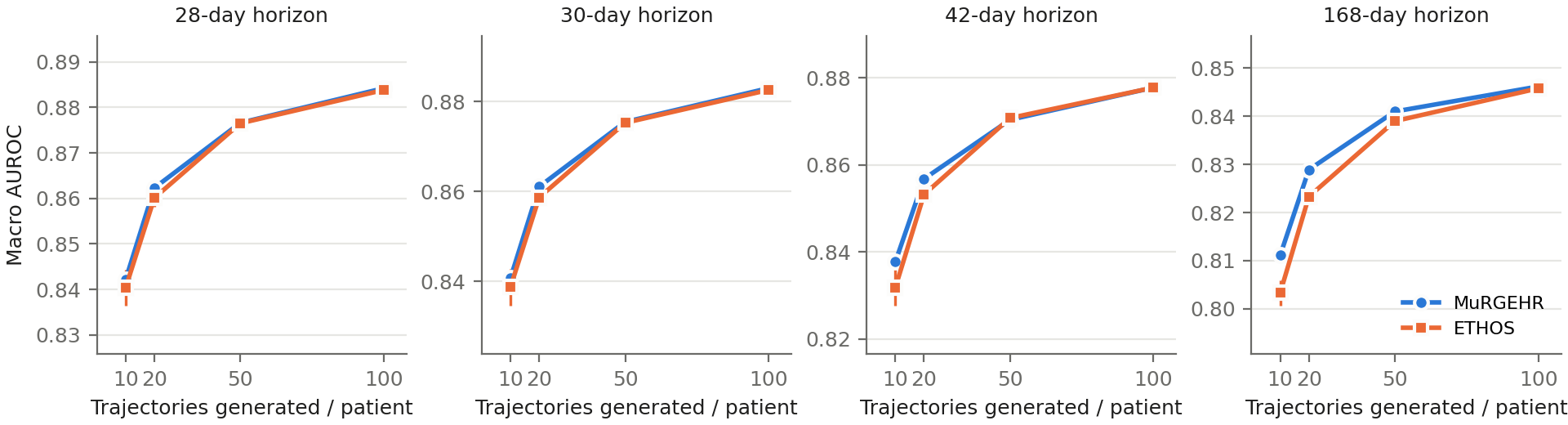}
    \caption{Macro AUROC as a function of the number of generated trajectories on Hospital A.}
    \label{fig:traj_auroc_hospa}
\end{figure}

\begin{figure}[H]
    \centering
    \includegraphics[width=1.0\textwidth]{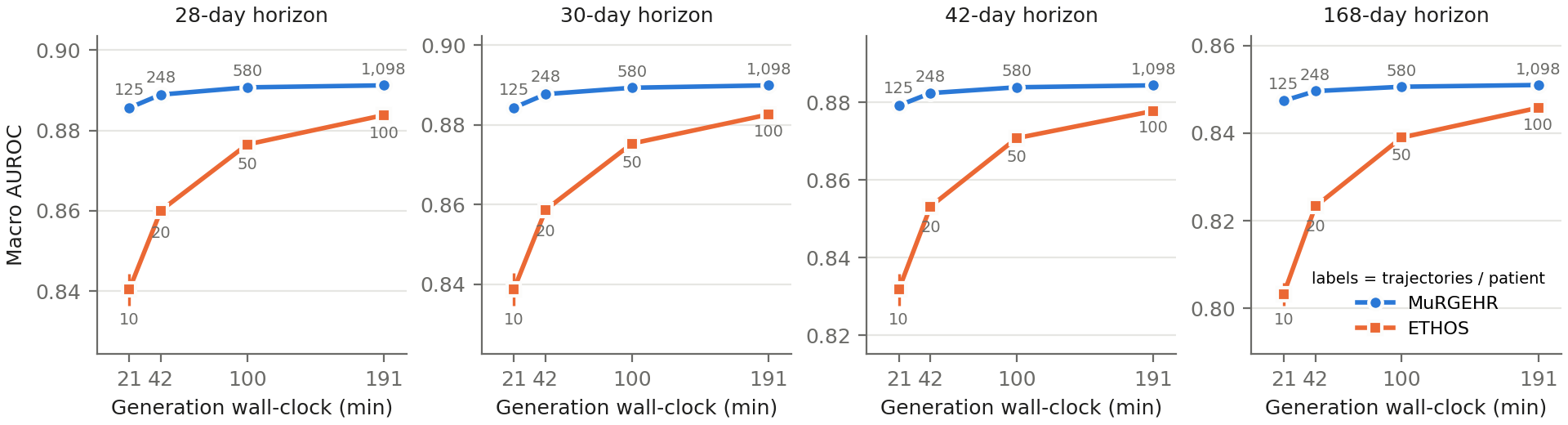}
    \caption{Macro AUROC as a function of generation wall-clock time on Hospital A.}
    \label{fig:walltime_auroc_hospa}
\end{figure}

Figures~\ref{fig:reliab_ehrshot}--\ref{fig:calib_hosp_a} repeat the calibration analysis of
Section~\ref{sec:calibration} for EHRSHOT and Hospital A. Figures~\ref{fig:traj_auroc_ehrshot_mimic}
and~\ref{fig:traj_auroc_hospa} show macro AUROC as a function of the number of generated
trajectories, and Figure~\ref{fig:walltime_auroc_hospa} shows macro AUROC as a function of
generation wall-clock time on Hospital A.

\clearpage
\section{Data processing}\label{app:data}

\paragraph{Sources and splits.} We use MIMIC-IV \citep{mimic}, EHR-SHOT
\citep{ehrshot}, and Hospital A and report metrics in Table \ref{tab:datasets} and \ref{tab:prevalence}. We split by patient IDs for MIMIC and Hospital A, and we use the provided patient splits for EHRSHOT. We use an aggressive subset of the original codes to make generation tractable for the fine-grained baselines. This filtering only leaves codes for evaluated outcomes, trajectory boundaries (admissions and discharges), leukocyte, platelet, hemoglobin, creatinine, and hematocrit labs, death, and birth \citep{morgen}. We define the abnormal labs to be greater than 2.3 mg/dL for creatinine, less than 24.6\% for hematocrit, less than 8.0 g/dL for hemoglobin, less than 5.1 K/uL for leukocyte (WBC), and less than 86.0 K/uL for platelet \citep{morgen}. We use age as a feature for MIMIC and Hospital A, and use demographic information, such as gender, race, and ethnicity.  

We add an end-of-sequence token to the codeset and do not fill with end of sequence tokens, it is instead padded with empty tokens. These padded zeros are not included in the loss. During generation we truncate at the first eos. We have an eos per resolution. 

\section{Training details}\label{app:training}

\subsection{Our models}

We train all of our models using AdamW at a peak learning rate of 3e-4, with 5,000 steps of linear warmup and cosine decay to 1e-5. On our experiments, the schedule leads to about 2.5x faster convergence. We use early stopping on the validation loss with an absolute improvement to the validation loss (1e-4) and a batch size of 256. We set the maximum iterations to 100k. 

\subsection{ETHOS}
We train ETHOS following https://github.com/Oufattole/ethos-eic. We use the same architecture described in the original implementation of 6 layers, 12 heads, and 768 width. We change the context size (number of tokens) to match our models by using 280 tokens of past history and 224 tokens of future generation (all anchored at discharge). Past history is derived from the 280 most recent tokens from the entire patient record and may include events prior to the 280 days of past history the other models use. 

\subsection{Inference}
For the latency and token usage per trajectory, we use 50 warmup iterations and average over the following 100 iterations. MIMIC and EHRSHOT were run on nvidia V100s while Hospital A was run on nvidia A100s. 

For the baseline single resolution autoregressive models and the implemented event stream, we use KV Caching during rollout. 

\subsection{ECE}
 Each discharge’s predicted probability is the fraction of its generated trajectories in which the outcome of interest occurred before the time horizon of interest. The discharges are sorted by predicted probability and split into 10 equal count bins. We then calculate the ECE as the bin size weighted mean absolute difference between the mean predicted probability and the observed event rate in each bin. 

\section{Limitations}
We recognize that over-estimating risk at long time horizons is a limitation of the approach. It should be noted, however, that for the most deleterious outcomes (e.g. death, heart failure etc.) over-estimating risk is less harmful than underestimating risk, as under-estimating risk of such adverse events may delay beneficial therapies to those patients at highest risk. The trade-off being that risk over-estimation may lead to unnecessary follow-up procedures for some patients. 

\end{document}

%% file: math_commands.tex
\usepackage{amsmath,amsfonts,bm}

\def\eqref#1{equation~\ref{#1}}

\def\1{\bm{1}}

\DeclareMathAlphabet{\mathsfit}{\encodingdefault}{\sfdefault}{m}{sl}
\SetMathAlphabet{\mathsfit}{bold}{\encodingdefault}{\sfdefault}{bx}{n}